\documentclass{article}

\usepackage{arxiv}

\usepackage[utf8]{inputenc} 
\usepackage[T1]{fontenc}    
\usepackage{hyperref}       
\usepackage{url}            
\usepackage{booktabs}       
\usepackage{amsfonts}       
\usepackage{nicefrac}       
\usepackage{microtype}      
\usepackage{lipsum}		
\usepackage{graphicx}
\usepackage{natbib}
\usepackage{doi}
\usepackage{amsmath}
\usepackage{tikz}
\usepackage{geometry}
\usepackage{tikz}
\usepackage{booktabs}
\usepackage{tabularx}
\usepackage{array}
\usepackage{fontawesome5}
\usetikzlibrary{positioning, arrows.meta, shapes.misc}
\usetikzlibrary{mindmap, shadows, positioning, backgrounds}
\usetikzlibrary{positioning, shapes, arrows.meta}
\usepackage{amsmath, amssymb}
\title{OrchardWorld-Sim: Physics-Grounded Action-Conditioned World Models for Robotic Apple Harvesting in Digital Orchards}

\author{%
\href{https://orcid.org/0000-0002-5417-6744}{\includegraphics[scale=0.06]{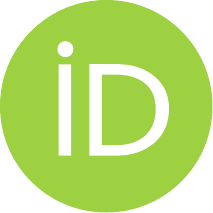}\hspace{1mm}Ranjan Sapkota\textsuperscript{1,2*}} \quad
\href{https://orcid.org/0000-0002-8098-1616}{\includegraphics[scale=0.06]{orcid.pdf}\hspace{1mm}Konstantinos I.~Roumeliotis\textsuperscript{3,4*}} \\[1ex]
\textsuperscript{1} Cornell University, Department of Biological and Environmental Engineering, Ithaca, NY 14850, USA \\
\textsuperscript{2}Oregon State University, School of Mechanical, Industrial, and Manufacturing Engineering,  Corvallis, OR 97331, USA \\
\textsuperscript{3}University of the Peloponnese, Department of Informatics and Telecommunications,  Tripoli 22131, Greece \\
\textsuperscript{4}University of the Peloponnese,Department of Management Science and Technology, Tripoli 22131, Greece \\[1ex]
\textsuperscript{*}Corresponding authors:
\href{mailto:sapkotar@oregonstate.edu}{sapkotar@oregonstate.edu};
\href{mailto:k.roumeliotis@uop.gr}{k.roumeliotis@uop.gr}
}

\renewcommand{\shorttitle}{OrchardWorld-Sim: Action-Conditioned World Models for Robotic Apple Harvesting}

\hypersetup{
    pdftitle={OrchardWorld-Sim: Physics-Grounded Action-Conditioned World Models for Robotic Apple Harvesting in Digital Orchards},
    pdfsubject={World Models and Robotic Apple Harvesting in Digital Orchards},
    pdfauthor={Ranjan Sapkota, Konstantinos I. Roumeliotis},
    pdfkeywords={OrchardWorld-Sim, World Models, Action-Conditioned Models, Physics-Grounded Simulation, Robotic Apple Harvesting, Digital Orchards, Agricultural Robotics}
}

\begin{document}
\maketitle

\begin{abstract}
Robotic apple harvesting is constrained not only by fruit detection but also by uncertain detachment, compliant branch motion, foliage occlusion, and potentially harmful robot--canopy interaction. Collecting sufficient physical interaction data in commercial orchards is costly, seasonal, and difficult to reproduce safely. We present \textbf{OrchardWorld-Sim}, a physics-grounded digital-orchard workflow that uses randomized-action and checkpoint-restored trajectories to learn action-conditioned predictive models for apple-harvesting robots. Built on OrchardBench, the workflow generates synchronized RGB-D observations, robot state, executed actions, contact events, fruit-detachment outcomes, and post-action observations across domain-randomized canopies. A 15.4\,M-parameter latent-dynamics model predicts harvest success, fruit detachment, branch contact, damage, target visibility, and execution time to rank candidate actions and abstain when expected utility is low. From 20,394 valid decisions collected on 4,880 randomized trees, the model improved detachment prediction over detector-only features (AUROC 0.778 versus 0.664) and harvest-success prediction (AP 0.469 versus 0.245). An action-aware gradient-boosted baseline without images came close on success and contact ranking, whereas the world model was clearly better at predicting detachment. On 16 unseen procedural tree-generation seeds, calibrated action selection achieved 56.4\% harvest success per attempt and 37.4\% branch contact, versus 33.1\% and 61.6\% for detect-and-pick. A checkpoint-restored analysis further showed that lateral corridors are optimal for a minority of individual fruit states despite their poorer average performance. All results are simulation-only. The study establishes a reproducible foundation for physics-aware target selection and a staged pathway to sim-to-real validation. Code and data are publicly available through
\href{https://github.com/SustainableFieldRoboticsLab/OrchardWorld}
{\mbox{\faGithub\enspace OrchardWorld}}
and archived on
\href{https://doi.org/10.5281/zenodo.23572538}
{Zenodo (DOI: 10.5281/zenodo.23572538)}.
\end{abstract}


\section{Introduction}
\label{sec:introduction}
Apple production requires repeated physical interventions, including pruning, blossom or green-fruit thinning, crop-load adjustment, harvest, and post-harvest sanitation \cite{kon2018apple,verma2023review}. Each operation requires a robot to interpret a cluttered canopy, identify an agronomically appropriate target, and execute a physical action without damaging retained fruit or fruiting wood \cite{Bac2014Review,Silwal2017Harvester,pawikhum2026machine,tong2026apple}. While orchard perception, pose estimation, and motion planning have improved, a visible apple is not necessarily a feasible or safe target. An approach may be occluded, a branch may obstruct the arm, a fruit may be poorly attached, or contact may alter the visual scene required for subsequent actions.

Most field systems therefore combine target detection with a prescribed reach--grasp--pull or cut primitive and evaluate performance in a limited number of orchard blocks or seasons \cite{Silwal2017Harvester,baeten2008autonomous,bu2022design,hu2022simplified,feng2023design,li2023multi,velasquez2025compact}. Such experiments are indispensable for validating real hardware, yet they are costly and cannot safely collect repeated physical outcomes for many candidate actions from the same canopy state. This makes it difficult to answer operational questions before contact: which approach direction should be attempted, when should a target be deferred, and when should a robot change its viewpoint rather than force an unsafe interaction? The same decision problem arises in thinning and pruning, where selecting the wrong target or trajectory may have irreversible biological and economic consequences \cite{hussain2022green,pawikhum2023design,you2022precision,you2023semiautonomous}.

Physics-grounded simulation provides a complementary source of repeatable interaction data. OrchardBench represents procedurally grown apple trees with compliant articulated branches, detachable fruit, foliage-driven occlusion, and a mobile manipulator with wrist-mounted RGB-D sensing \cite{Munn2026OrchardBench}. NVIDIA Newton provides GPU-accelerated rigid-body and articulated-body simulation for robot learning, enabling large batches of physically parameterized environments \cite{Newton2026}. In this setting, an action can be executed thousands of times under controlled variation in canopy architecture, foliage, fruit load, illumination, stem force, and branch mechanics. Complementary procedural resources, including TreeSim-LPy, can eventually extend the range of modern orchard geometries and labels \cite{TreeSimLPY}; however, TreeSim-LPy assets are not used in the experiments reported here.

Action-conditioned world models learn predictive representations of future outcomes from observations and actions \cite{Ha2018WorldModels,Hafner2021DreamerV2,Hafner2023DreamerV3}. For orchard manipulation, their value is not merely visual prediction. A useful model must anticipate fruit detachment, collection into a bin, branch contact, damage, visibility loss, and action time. It must also support abstention because a robot that recognizes an uncertain or low-value target can defer it to a human or a later viewpoint. The central question of this study is therefore: \emph{can a predictive model trained on physically simulated interactions improve action selection for apple harvesting relative to reactive and detector-only controls?}

\begin{figure}[h!]
    \centering
    \includegraphics[width=0.95\linewidth]{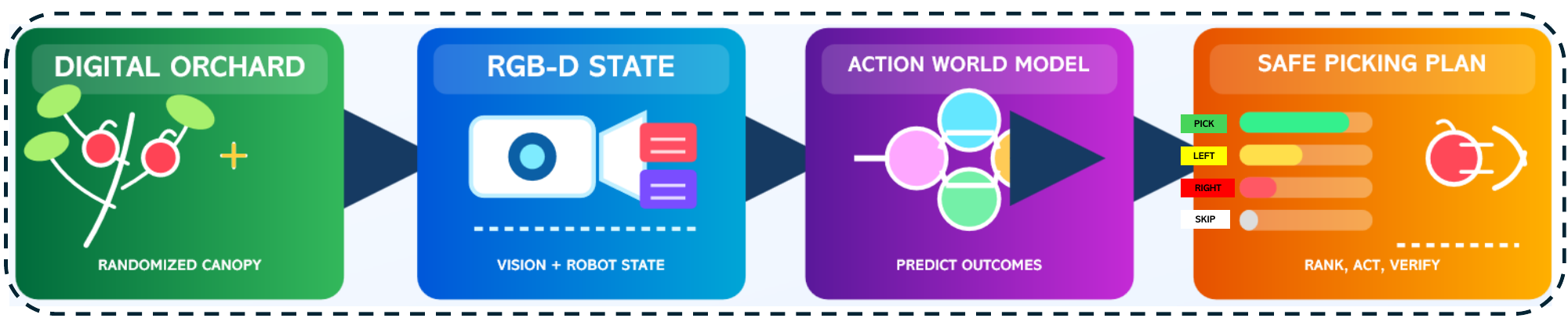}
    \caption{OrchardWorld-Sim workflow and translational boundary. The reported work constructs a physics-grounded digital orchard (Stage~1) and trains/evaluates action-conditioned models in GPU simulation (Stage~2). The red dashed stages---sim-to-real adaptation and physical-robot deployment---are future work and are not represented by the reported performance metrics.}
    \label{fig:workflow}
\end{figure}

\begin{figure}[h!]
    \centering
    \includegraphics[width=0.95\linewidth]{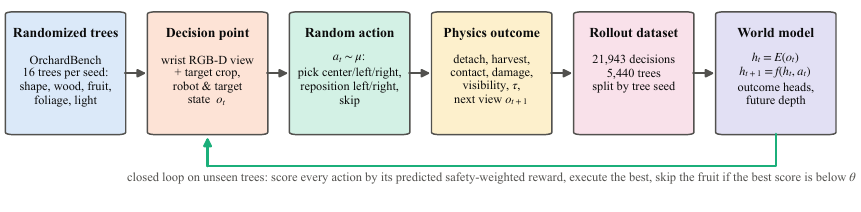}
    \caption{Interventional learning pipeline. Randomized trees generate wrist RGB-D observations and robot/target state. A behavior policy executes one action, stores the physical outcome and post-action state, and produces seed-disjoint training data. During closed-loop evaluation, the model ranks candidate actions and can defer a fruit using \texttt{skip}.}
    \label{fig:pipeline}
\end{figure}

We introduce \textit{OrchardWorld-Sim}, a digital-orchard workflow that stops at the first two stages of a four-stage translational program: (1) construct a physically grounded digital model containing geometry, mass, joints, actuators, and sensors; (2) use GPU physics to generate interactions and train/evaluate predictive control models; (3) adapt simulation using randomized physics, sensor noise, and real measurements; and (4) deploy and refine the system on physical robots. This article reports only Stages~1--2 (Fig.~\ref{fig:workflow}; the learning pipeline is shown in Fig.~\ref{fig:pipeline}). It does \emph{not} claim physical-robot validation or sim-to-real transfer. The contributions are:
\begin{enumerate}
  \item an interventional and seed-disjoint OrchardBench dataset of RGB-D observations, robot state, randomized actions, and physically simulated action outcomes;
  \item a compact action-conditioned latent-dynamics model and safety-aware abstaining planner;
  \item controlled comparisons with reactive and detector-based policies, calibration, ablation, robustness, and checkpoint-restored counterfactual analyses; and
  \item a transparent account of the simulator assumptions, failure modes, instability, and a staged plan for physical calibration and deployment.
\end{enumerate}

\section{Materials and methods}
\label{sec:methods}

\subsection{Digital orchard and GPU physics}
\label{sec:environment}

The primary environment is OrchardBench \cite{Munn2026OrchardBench}, executed with NVIDIA Newton~1.3.0, MuJoCo-Warp~3.8.1, and Warp~1.14.0. Each environment contains a procedurally generated apple tree with branch capsules connected by torsional spring--dampers, detachable apples tethered to spurs, foliage that occludes the canopy, and randomized illumination. Branch stiffness follows the benchmark's beam-based construction; branches can rupture when bending moment exceeds a specified threshold. Apples detach under sustained pull or stem tension of 14--23~N. The simulator exposes geometry, mass, joints, motor-driven robot dynamics, camera observations, contacts, and physical outcome labels, thereby implementing Stage~1 of the proposed program.

Each procedural tree-generation seed defines a stochastic L-system tree topology; its 16 batched replicas differ in growth habit, wood stiffness and density, rupture strength, fruit traits, leaf traits, and illumination. Foliage density is sampled from $\{0.2,0.6,1.0,1.4\}$ and fruit load from $\{20,35,50\}$ apples. Each tree grows 55--100\% of these apples, with remaining sites represented as unpickable buds, yielding approximately 15, 27, or 39 visible apples per tree. Splits are separated by tree-generation seed rather than image frame, so neither a topology nor its 16 domain-randomized replicas cross the train, validation, or test partitions.

\subsection{Robot platform and action geometry}
\label{sec:robot}

Each environment contains a Clearpath Ridgeback omnidirectional base carrying a 7-DoF Franka FR3 arm, a two-finger Franka Hand, a wrist RGB-D camera ($192\times144$ pixels, $75^\circ$ vertical field of view, 5~Hz pinhole model), and a $0.3\times0.3$~m on-board collection bin. The reported geometry is therefore tied to a specific commercially available robot morphology, although it remains simulated. The usable arm reach is 0.83~m; fruit at heights from 0.45 to 1.32~m are considered serviceable, and the base aligns at a 0.62--0.80~m stand-off before a decision point.

The fixed low-level primitive follows a horizontal reach--grasp--pull--transport--drop cycle \cite{Silwal2017Harvester}. The arm moves to a pre-grasp point 0.16~m behind the fruit, advances and closes the fingers, retracts up to 0.32~m along the same near-horizontal direction until the fruit detaches, transports it to the bin, and releases it. A complete cycle takes approximately 6.5~s. OrchardWorld-Sim does not propose a new grasp controller; it tests whether the decision layer can select when and how that primitive should be used.

\begin{figure}[h!]
    \centering
    \includegraphics[width=0.95\linewidth]{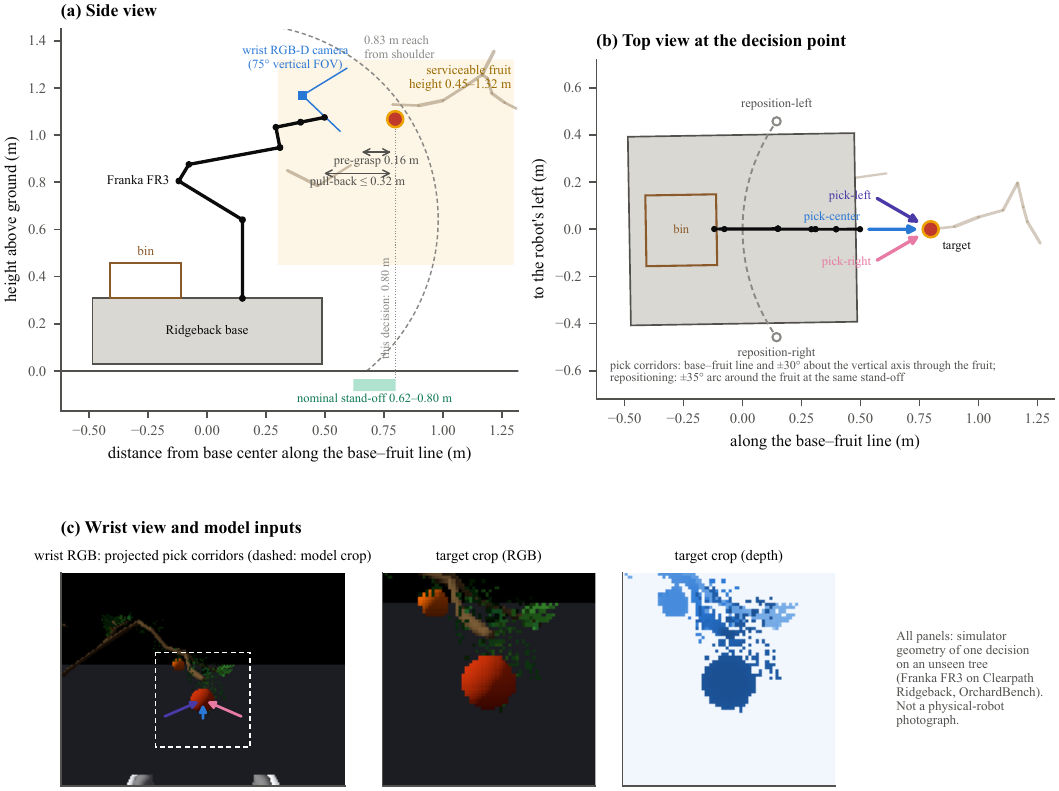}
    \caption{Robot platform and decision geometry, drawn from the simulator state of one decision on an unseen tree (Franka FR3 on a Clearpath Ridgeback in OrchardBench; not a physical-robot photograph). (a) Side view in the vertical plane through the base center and the target: chassis, on-board bin, FR3 link positions in the observation pose, wrist RGB-D camera ($75^\circ$ vertical field of view), the 0.83~m reach from the shoulder, the 0.45--1.32~m serviceable fruit band, the 0.62--0.80~m nominal stand-off band, and the 0.16~m pre-grasp and up to 0.32~m pull-back distances; nearby branches are shown in brown. (b) Top view: the pick-center corridor along the base--fruit line, the pick-left/right corridors rotated by $\pm30^\circ$ about the vertical axis through the fruit, and the $\pm35^\circ$ reposition arcs at constant stand-off with their goal positions. (c) Wrist RGB view with the three corridors projected into the image, and the target-centered RGB and depth crops given to the model.}
    \label{fig:robot}
\end{figure}

\subsection{Interventional rollout generation}
\label{sec:rollouts}

The benchmark's autonomous picker retains navigation, target alignment, low-level inverse kinematics, grasping, recovery, and transport. OrchardWorld-Sim inserts a decision point before each target. Because the base has already aligned, the decision concerns the approach corridor and viewing frame (Fig.~\ref{fig:robot}), not global path planning. The action set is
\begin{equation}
\begin{aligned}
\mathcal{A}=\{&\mathtt{pick\mbox{-}center},\mathtt{pick\mbox{-}left},\mathtt{pick\mbox{-}right},\\
&\mathtt{reposition\mbox{-}left},\mathtt{reposition\mbox{-}right},\mathtt{skip}\}.
\end{aligned}
\label{eq:actions}
\end{equation}
Pick-center follows the base--fruit corridor. Pick-left and pick-right rotate that near-horizontal corridor by $\pm30^\circ$ about the vertical axis through the fruit. Repositioning retracts the arm, drives the omnidirectional base along a $\pm35^\circ$ arc at the same stand-off, and re-aims the camera; it changes viewpoint but cannot harvest by itself. \texttt{Skip} defers the fruit. Vertical approach corridors were deliberately excluded to keep the initial action set small; no claim is made that pitched approaches are inferior. They are an explicit future ablation.

At each decision point, we store pre-action observation $o_t$, an action $a_t$, physical outcomes, and post-action observation $o_{t+1}$. The randomized behavior policy assigns probability 0.20 to each pick, 0.15 to each reposition, and 0.10 to skip. Thus, every action has support for estimating $P(y\mid o,a)$, but the original rollout dataset is interventional rather than counterfactual: it contains one executed action and one realized outcome per state. The benchmark selects as target the nearest detection that has been confirmed in three consecutive frames and lies within the service band, not a random fruit and not every fruit. Up to four decisions are allowed per target. In a 60-s closed-loop episode of 16 trees, detect-and-pick engaged on average 44.9 targets and made 42.4 pick attempts (about 2.8 targets per tree, roughly 10\% of the approximately 27 visible apples at the nominal fruit load) and harvested 12.6 fruit; the calibrated planner engaged 48.8 targets but attempted only 15.2 picks and harvested 8.4 fruit (16 evaluation seeds). The number of fruit handled per episode is therefore limited by the pick-cycle time and navigation, not by the number of available fruit.

The dataset includes RGB-D views, joint positions and velocities, end-effector pose, detector-derived target geometry, action, detachment, harvest success, branch contact, damage, visibility, execution time, branch displacement, target displacement, contact count, and fruit pull force. Branch contact is counted when signed robot--wood distance is below 2~mm and the affected canopy region is displaced by at least 5~cm away from the target spur. Damage denotes a snapped branch or dropped non-target fruit. Robot--branch force is not available from the simulator and is not reported. The safety-weighted utility is
\begin{equation}
r=\mathbf{1}[m]-0.25\mathbf{1}[b]-\mathbf{1}[k]-0.01\tau,
\label{eq:reward}
\end{equation}
where $m$, $b$, $k$, and $\tau$ denote harvest success, branch contact, damage, and action duration, respectively.

\subsection{Perception realism and simulator boundary}
\label{sec:perception}

The decision model receives detector-derived rather than ground-truth target pose. OrchardBench's depth-only sphere-fit detector uses geometric radius and residual gates, pixel consistency, silhouette tests, a 1.35~m range cap, and three-frame track persistence. Over 21,943 decision observations, 56.8\% had a live target detection; the remaining frames used a persistent track. When detected, mean target-height error was 2.8~mm (8.1~mm at the 90th percentile), but detection deteriorated strongly as ground-truth occlusion increased (Table~\ref{tab:perception}). Phantom tracks occurred and were later abandoned or blacklisted.

However, several quantities are idealized. Camera intrinsics/extrinsics are exact, depth is ray-cast without sensor-noise or calibration-error models, and the close-range grasp servo uses the simulator's live apple position when the gripper occludes the wrist camera. This last mechanism is a benchmark stand-in for close-range re-detection; it is unavailable to the decision model but makes the physical grasp less sensitive to localization error than a real system. All outcomes should therefore be interpreted as simulation evidence, not as estimates of field performance.

\begin{table}[t]
\centering\footnotesize
\caption{Detector behavior by ground-truth occlusion in logged decision observations.}
\label{tab:perception}
\setlength{\tabcolsep}{3pt}
\begin{tabular}{@{}lrr@{}}
\toprule
Occlusion & Live detection (\%) & Mean $|z|$ error (mm)\\
\midrule
0--10\% & 74.5 & 2.6\\
10--25\% & 43.8 & 3.9\\
25--45\% & 26.7 & 3.3\\
45--70\% & 8.2 & 4.2\\
$\geq$70\% & 0.3 & 26.5\\
\bottomrule
\end{tabular}
\end{table}

To quantify sensitivity to these idealizations, we ran a post-training localization-noise experiment without retraining (Section~\ref{sec:noise}). Noise was injected in two places. (A) Decision inputs only: zero-mean Gaussian noise ($\sigma=5$, 10, or 20~mm) on every valid depth pixel and on the target position from which all detector-derived features, the image coordinates, and the target crop are computed, or detection dropout (10\% or 20\%) that blanks the detection features exactly as a missed detection would; the robot's own track and motion remained noise-free. (B) Execution: the grasp servo aimed at the true fruit position plus a per-attempt offset $b\sim\mathcal{N}(0,\sigma^2 I)$, $\sigma=5$, 10, or 20~mm, while the capture conditions were still evaluated on the true fruit position, so a mis-aimed hand could fail to catch the fruit.

\subsection{Action-conditioned world model}
\label{sec:model}

The observation is $o_t=\{I^{RGB}_t,I^D_t,x_t\}$, where $I^{RGB}_t$ and $I^D_t$ comprise a $72\times96$ wrist RGB-D view and a $64\times64$ target-centered RGB-D crop. The 54-dimensional vector $x_t$ contains Franka arm and finger joint positions, joint velocities, base velocity, end-effector pose, detector track position, radius and residual statistics, visibility-related features, target distance/height, and action-history variables. Appendix Table~\ref{tab:state} enumerates all 54 variables with units and sources; no ground-truth fruit pose is included.

Two visual tokenizers and a state token are fused by a four-layer, eight-head Transformer (width 256) to produce latent state $h_t=E_\phi(o_t)$. An action-modulated transition predicts post-action latent state and outcomes:
\begin{equation}
\hat h_{t+1}=f_\theta(h_t,a_t), \qquad
\hat y_t=G_\psi(\hat h_{t+1}),
\label{eq:worldmodel}
\end{equation}
where $\hat y_t$ predicts detachment $d$, target visibility $v$, branch contact $b$, damage $k$, harvest success $m$, and action duration $\tau$. Detachment, visibility, contact, damage, and harvest success are binary (0/1) outcomes predicted as probabilities; action duration $\tau$ is continuous (seconds) and predicted as an expected value. The model has 15.4~M parameters. This architecture was selected as a compact joint predictor for heterogeneous visual and state inputs, action conditioning, and multiple physical outcomes, rather than as a claim that Transformers are uniquely optimal. We compare it with RGB-only, RGB-D, state ablations, a no-action model, a TD-MPC2-style latent model \cite{Hansen2024TDMPC2}, and frozen V-JEPA~2 features \cite{Assran2025VJEPA2}.

The objective is
\begin{equation}
\begin{aligned}
\mathcal{L}={}&\lambda_o\mathcal{L}_{\mathrm{obs}}+\lambda_d\mathcal{L}_{\mathrm{detach}}+\lambda_v\mathcal{L}_{\mathrm{visibility}}\\
&+\lambda_b\mathcal{L}_{\mathrm{branch}}+\lambda_k\mathcal{L}_{\mathrm{damage}}+\lambda_m\mathcal{L}_{\mathrm{success}}\\
&+\lambda_c\mathcal{L}_{\mathrm{continuous}}+\lambda_2\mathcal{L}_{\mathrm{2step}}.
\end{aligned}
\label{eq:loss}
\end{equation}
Binary outcomes use weighted binary cross-entropy and continuous outcomes (target and canopy displacement, duration, and contact count) use Huber loss; the post-action depth map uses an L1 loss. Positive-class weights are clipped to $[1,20]$. Models use AdamW with learning rate $3\times10^{-4}$, weight decay 0.05, batch size 256, bfloat16, and a cosine schedule for up to 40 epochs; validation selects the best checkpoint.

\subsection{Planning, baselines, and statistical evaluation}
\label{sec:planning}

For each candidate action, the planner evaluates the expected utility
\begin{equation}
\begin{aligned}
S(a)={}&P(m{=}1\mid a)-0.25P(b{=}1\mid a)\\
&-P(k{=}1\mid a)-0.01\hat\tau(a).
\end{aligned}
\label{eq:score}
\end{equation}
For a reposition action, a discounted estimate of the best subsequent pick is added. The controller executes the highest-scoring action or abstains with \texttt{skip} if all actions fall below a validation-selected threshold $\theta$. Platt scaling is fit only on validation seeds before threshold selection. Thresholds are selected using self-normalized inverse-propensity scoring (SNIPS) \cite{Swaminathan2015SNIPS}, with weights $w_i=\mathbf{1}[a_i=\pi(x_i)]/\mu(a_i)$ on the validation decisions. On the 2,156 validation decisions (including skips), the effective sample size $(\sum w)^2/\sum w^2$ at the selected threshold was 254--284 for the three calibrated models and 268--280 for the uncalibrated models (284--318 and 301--314 decisions matched the evaluated policy, respectively), and 243 for the selective detector.

The comparison policies are whole controllers that share the same robot, environment, action interface, low-level pick primitive, decision cap, and seed sets: (i) detect-and-pick executes a nominal center pick; (ii) reactive retry repeats center picks after failure; and (iii) selective detector uses detector features and a validation-selected abstention threshold. Metrics are harvest and detachment per pick attempt, contact and damage per non-skip action, fruit per robot-minute, actions per harvested fruit, and Eq.~\eqref{eq:reward} per robot-minute. Offline prediction uses AUROC, average precision (AP), Brier score, expected calibration error (ECE; 15 bins), and future-state mean absolute error. We use 95\% tree-seed bootstrap confidence intervals, paired tests across seed-level results, and Holm correction where multiple matched-throughput comparisons are made \cite{Holm1979}. Uncorrected Wilcoxon signed-rank $p$ values are reported alongside the paired $t$ tests for every matched comparison, including non-significant ones (Table~\ref{tab:matched}).

\subsection{Computing and reproducibility}

\begin{figure}[h!]
    \centering
    \includegraphics[width=\linewidth]{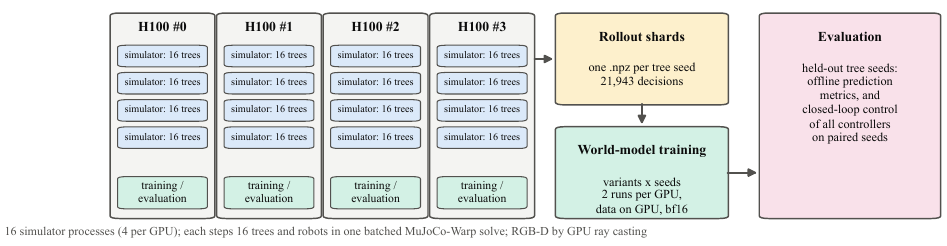}
    \caption{Parallel computing workflow. Independent GPUs generate seed-indexed rollout shards and run compact-model variants in parallel. This is not distributed data-parallel training. Scaling to larger models and multi-site calibrated digital orchards is a future computing objective.}
    \label{fig:compute}
\end{figure}

Experiments ran on four NVIDIA H100 NVL GPUs (96~GB each) and an Intel Xeon Platinum~8452Y CPU (36 cores). Sixteen simulator processes, four per GPU, each advanced 16 trees in a batched solve. Compact-model variants were scheduled independently, two per GPU. Thus, the reported workflow uses parallel multi-GPU rollout generation and parallel experiment execution (Fig.~\ref{fig:compute}); it does not claim distributed data-parallel model training. Initial rollout collection required 4.5~h, and the main study used approximately 12.5~h wall time (at most 50 GPU-hours). The checkpoint-restored extension required an additional 3.69~h wall time (14.7 GPU-hours). Code, pinned environments, configuration files, seeds, logs, and per-episode outputs are intended for public release.

\section{Experiments and results}
\label{sec:results}

\subsection{Dataset integrity and task difficulty}

Collection generated 21,943 logged decisions from 340 tree-generation seeds (5,440 domain-randomized trees), 18.5~M simulator steps, and 85.8 simulated robot-hours. Of 342 collection batches, two yielded no decisions. Thirty-five of the remaining 340 batches (10.3\%) reached non-finite physics states, usually after complex rupture/contact events, and their 1,549 decisions were excluded from learning and formal evaluation. Decisions completed before a wall-clock deadline (nine batches, 491 decisions) or runtime exception (one batch, 52 decisions) were retained because their logged state remained finite. The final learning set comprises 20,394 valid decisions: 14,602 training, 1,935 validation, and 1,767 test decisions with an executed non-skip action. Exclusion did not strongly favor successful outcomes: excluded versus retained harvest success was 23.5\% versus 21.3\% per pick, and contact was 64.4\% versus 68.2\% per non-skip action.

Table~\ref{tab:dataset} shows that the action outcomes are deliberately difficult. Nominal center picks detach fruit relatively often but collect substantially fewer fruit into the bin, while lateral corridors have lower average harvest rate and higher contact. The difference between detachment and collection motivates harvest success, not detachment alone, as the decision objective. A failure-mode analysis showed that many detached fruit are lost before successful grasp/transport rather than through insufficient pull force. Table~\ref{tab:failure} decomposes every pick attempt by its terminal event. Detachment records any separation of the target from its spur during the action, including fruit knocked off by the approaching hand before the grip closes; this occurred in 31.2\% of center picks and 44.4--44.5\% of lateral picks. Consequently, only 34.4\% of center picks (18.4--18.7\% of lateral picks) ever gripped the target, but 92.0\% of gripped center-pick fruit (86.5--89.3\% lateral) reached the bin. Of the 3,110 center picks that detached the target, 1,423 (45.8\%) delivered it to the bin. Pull failures (``stem too strong'') were below 0.1\% for all three corridors, so harvest success is limited mainly by events before the grip rather than by stem strength. The simulated robot can therefore drop or lose fruit, and harvest success requires the fruit to come to rest inside the bin.

\begin{table*}[t]
\centering\footnotesize
\caption{Rollout outcomes over all 21,943 logged decisions. The values include 1,549 later-excluded decisions from batches terminated by non-finite physics; these are not used for model fitting or evaluation.}
\label{tab:dataset}
\begin{tabular}{lrrrrrr}
\toprule
Action & $n$ & Detach (\%) & Harvest (\%) & Contact (\%) & Damage (\%) & Duration (s)\\
\midrule
pick-center & 4,526 & 68.7 & 31.7 & 63.5 & 34.2 & 2.3\\
pick-left & 4,448 & 66.4 & 16.7 & 77.6 & 37.3 & 2.3\\
pick-right & 4,354 & 65.8 & 15.9 & 78.6 & 38.9 & 2.3\\
reposition-left & 3,201 & 1.6 & 0.0 & 55.2 & 22.7 & 4.4\\
reposition-right & 3,156 & 1.8 & 0.0 & 58.7 & 26.1 & 4.6\\
skip & 2,258 & -- & -- & -- & -- & 0.0\\
\bottomrule
\end{tabular}
\end{table*}

\begin{table}[t]
\centering\footnotesize
\caption{Terminal event of every pick attempt (\% of attempts; all 21,943 logged decisions, as in Table~\ref{tab:dataset}). ``No fruit at detection'': no apple within 15~cm of the tracked target when the grasp phase began; ``knocked off'' is the subset in which the target had already detached during the reach.}
\label{tab:failure}
\setlength{\tabcolsep}{3pt}
\begin{tabular}{@{}lrrr@{}}
\toprule
Terminal event & Center & Left & Right\\
\midrule
Harvested (fruit in bin) & 31.7 & 16.7 & 15.9\\
IK unreachable & 0.1 & 0.1 & 0.1\\
Reach stalled & 7.0 & 8.0 & 7.5\\
No fruit at detection & 43.0 & 58.9 & 59.0\\
\quad of which knocked off & 31.2 & 44.4 & 44.5\\
Grasp unreachable & 0.6 & 0.5 & 0.5\\
Grasp stalled & 14.8 & 13.7 & 14.5\\
Stem too strong / pull timeout & $<$0.1 & $<$0.1 & $<$0.1\\
Released outside bin & 2.7 & 2.0 & 2.4\\
\midrule
Fruit gripped (any) & 34.4 & 18.7 & 18.4\\
In bin given gripped & 92.0 & 89.3 & 86.5\\
\bottomrule
\end{tabular}
\end{table}

\subsection{Outcome prediction and calibration}

Table~\ref{tab:prediction} reports held-out prediction on 1,767 test decisions, including 1,199 pick attempts. Test base rates were 20.7\% for harvest success, 67.6\% for detachment, and 72.5\% for branch contact. The RGB-D-plus-state model achieved the strongest detachment AUROC (0.778), success AP (0.469, 2.27$\times$ the success base rate), and contact AUROC (0.772). The detector-feature baseline reached success AP 0.245, only 1.18$\times$ the base rate. Removing action input reduced success AP to 0.279, demonstrating that action conditioning is essential for associating otherwise similar target observations with distinct outcomes.

These values are not near-perfect because the pre-action observation is partially informative rather than a full physical state. Hidden branch geometry and future contact configurations are not completely observable, especially under heavy foliage. Moreover, success includes reach, grasp, detachment, transport, and bin placement. Repeated center picks from identical checkpoint-restored states agreed 96--99\% of the time across binary outcomes (Section~\ref{sec:counterfactual}), indicating that simulator randomness explains only a small portion of the remaining error. Three further analyses bound these explanations (Table~\ref{tab:prediction}). First, an information probe that retrained the model (three seeds) with the privileged stem strength and ground-truth occlusion of the target as two extra inputs changed test metrics by at most 0.014 (detachment AUROC $-0.008$, success AP $+0.010$, contact AUROC $-0.008$). These two variables therefore do not explain the remaining error, consistent with pull failures being rare and detachment being dominated by knock-off during the approach (Table~\ref{tab:failure}). Second, action-aware predictors without a world model were fitted on the same rows. Logistic regression with the action reached success AP 0.30--0.33 across three feature sets, whereas gradient-boosted trees on the 54-dimensional state plus the action reached success AP 0.459 and contact AUROC 0.771, close to the world model (0.469 and 0.772), but a lower detachment AUROC (0.728 versus 0.778). Much of the improvement over the detector baseline in success and contact ranking therefore comes from conditioning on the action together with robot and detector state; the image-based world model adds a clear gain for detachment and supplies the latent rollouts used to value repositioning. Whether a tree-ensemble planner would match the world model in closed loop was not tested. Third, averaging the three trained world models improved offline metrics slightly (detachment AUROC 0.788, success AP 0.491, contact AUROC 0.782) but not closed-loop performance (53.2\% versus 56.4\% success on the 16 seeds; paired difference $-3.2$ points, $p=0.35$).

\begin{table*}[t]
\centering\footnotesize
\caption{Held-out outcome prediction (mean $\pm$ standard deviation across three training seeds). ECE averages detachment, success, and contact. The lower block lists action-aware predictors without a world model (single fit), an oracle-feature information probe (privileged inputs; not deployable), and an ensemble of the three trained world models. -- = not computed.}
\label{tab:prediction}
\resizebox{\textwidth}{!}{%
\begin{tabular}{l*{7}{c}}
\toprule
Method & Detach AUROC & Success AP & Contact AUROC & ECE uncal. & ECE cal. & Depth MAE & Runtime (ms)\\
\midrule
Detector-feature baseline & 0.664 & 0.245 & 0.553 & 0.229 & -- & -- & 0.07\\
World model (RGB) & .744 $\pm$.009 & .398 $\pm$.006 & .717 $\pm$.008 & .160 & .045 & 46.6 & 9.6\\
World model (RGB-D) & .756 $\pm$.010 & .442 $\pm$.011 & .748 $\pm$.001 & .147 & .043 & 45.9 & 9.7\\
World model (RGB-D + state) & .778 $\pm$.003 & .469 $\pm$.011 & .772 $\pm$.008 & .149 & .036 & 45.2 & 9.7\\
World model (RGB + state) & .760 $\pm$.007 & .467 $\pm$.013 & .751 $\pm$.001 & .151 & .038 & 46.1 & 9.7\\
No action input & .757 $\pm$.006 & .279 $\pm$.012 & .719 $\pm$.003 & .166 & .033 & 46.2 & 9.8\\
TD-MPC2-style & .701 $\pm$.015 & .359 $\pm$.022 & .721 $\pm$.009 & .148 & .034 & 47.7 & 11.4\\
TD-MPC2-style + V-JEPA~2 & .756 $\pm$.014 & .387 $\pm$.025 & .758 $\pm$.006 & .141 & .038 & 47.8 & 77.0\\
\midrule
LR: detector features + action & .666 & .301 & .630 & -- & -- & -- & --\\
Gradient-boosted trees: state + action & .728 & .459 & .771 & -- & -- & -- & --\\
Oracle probe (+ stem strength, GT occlusion) & .770 $\pm$.011 & .479 $\pm$.008 & .764 $\pm$.003 & -- & -- & -- & --\\
Ensemble of three world models & .788 & .491 & .782 & .143 & .038 & -- & --\\
\bottomrule
\end{tabular}%
}
\end{table*}

\begin{figure}[h!]
    \centering
    \includegraphics[width=\linewidth]{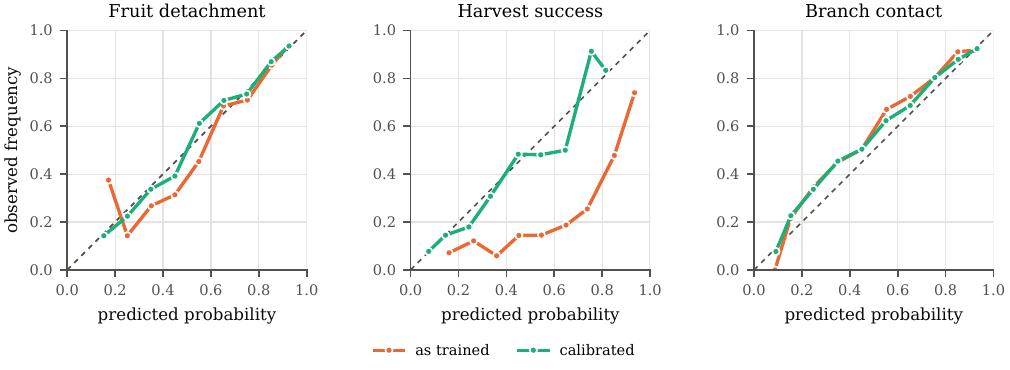}
    \caption{Reliability of detachment, harvest-success, and branch-contact probabilities before and after validation-only Platt scaling. The diagonal denotes perfect calibration.}
    \label{fig:calibration}
\end{figure}

Class-weighted training initially produced over-confident success probabilities. Validation-only Platt scaling \cite{Platt1999} reduced success ECE from 0.351 to 0.030 and Brier score from 0.27 to 0.14 (Fig.~\ref{fig:calibration}), without changing the ranking results in Table~\ref{tab:prediction}. Calibration therefore improves action selection by making the abstention threshold interpretable, rather than by improving the model's ordering of actions.

\subsection{Closed-loop target selection}

Table~\ref{tab:control} provides the primary 16-seed closed-loop evaluation. The uncalibrated world model increased success per attempt to 45.1\% while reducing contact to 49.0\%, relative to 33.1\%/61.6\% for detect-and-pick and 30.1\%/63.2\% for reactive retry. The calibrated planner is the strongest selected operating point: 56.4\% success, 37.4\% contact, 0.56 fruit per robot-minute, and positive safety-weighted return. Its lower throughput relative to reactive retry reflects selective abstention rather than an increase in low-level picking speed.

\begin{figure}[h!]
    \centering
    \includegraphics[width=\linewidth]{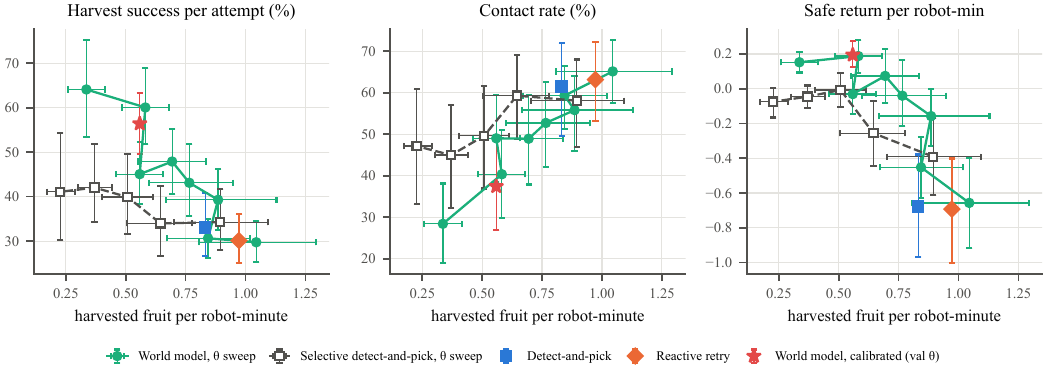}
    \caption{Success, branch contact, and safety-weighted return as a function of throughput on 16 unseen seeds. Curves sweep the abstention threshold; error bars are 95\% bootstrap intervals.}
    \label{fig:tradeoff}
\end{figure}

Figure~\ref{fig:tradeoff} and Table~\ref{tab:matched} show why comparison to a detector-only selective controller matters. Selectivity alone can reduce unsafe actions, but the world-model curve is superior at three of five matched-throughput points. At 0.69 versus 0.65 fruit per robot-minute, it gains 13.9 percentage points in harvest success and reduces contact by 10.4 points. This is evidence for improved simulated target selection, not a claim that the underlying grasp primitive has become field-ready.

\begin{table*}[t]
\centering\footnotesize
\caption{Closed-loop performance on 16 unseen tree-generation seeds. Brackets are 95\% tree-seed bootstrap confidence intervals.}
\label{tab:control}
\begin{tabular}{lcccc}
\toprule
Controller & Harvest success (\%) & Contact (\%) & Fruit/robot/min & Safe return\\
\midrule
Detect-and-pick & 33.1 [26.8,40.8] & 61.6 [49.6,71.9] & .83 [.68,.99] & $-$0.68 [$-$0.97,$-$0.38]\\
Reactive retry & 30.1 [25.1,36.1] & 63.2 [53.2,72.3] & .97 [.81,1.14] & $-$0.69 [$-$1.00,$-$0.40]\\
Selective detector & 42.0 [34.2,51.9] & 45.0 [32.3,57.1] & .37 [.30,.44] & $-$0.05 [$-$0.11,.02]\\
World model, uncalibrated & 45.1 [38.4,52.3] & 49.0 [38.4,59.5] & .56 [.46,.66] & $-$0.03 [$-$0.14,.08]\\
World model, calibrated & \textbf{56.4} [49.7,63.4] & \textbf{37.4} [26.8,48.4] & .56 [.45,.67] & \textbf{.19} [.12,.27]\\
\bottomrule
\end{tabular}
\end{table*}

\begin{table*}[t]
\centering\footnotesize
\caption{World model minus selective detector at matched throughput. $p$ values are Holm-corrected paired tests, Holm-adjusted over the five pairs separately for each metric. The last column gives uncorrected Wilcoxon signed-rank $p$ values for success / contact / safe return (16 paired seeds).}
\label{tab:matched}
\begin{tabular}{lcccc}
\toprule
Matched throughput & $\Delta$ success (points) & $\Delta$ contact (points) & $\Delta$ safe return & Wilcoxon $p$\\
\midrule
.89 vs .90 & +5.0 [$-$0.3,+10.7], $p=.22$ & $-$2.3, $p=.90$ & +.23 [.04,.44], $p=.09$ & .13 / .47 / .058\\
.69 vs .65 & \textbf{+13.9} [4.6,23.8], $p=.047$ & \textbf{$-$10.4}, $p=.020$ & \textbf{+.33} [.14,.51], $p=.012$ & .016 / .006 / .005\\
.56 vs .51 & +5.2, $p=.30$ & $-$0.6, $p=.90$ & $-$0.02, $p=.57$ & .19 / .96 / .35\\
.34 vs .37 & \textbf{+22.1}, $p=.002$ & \textbf{$-$16.6}, $p=.042$ & \textbf{+.20}, $p=.004$ & .001 / .020 / .005\\
.34 vs .23 & \textbf{+23.0}, $p=.001$ & \textbf{$-$18.7}, $p=.039$ & \textbf{+.23}, $p=.001$ & .001 / .017 / $<$.001\\
\bottomrule
\end{tabular}
\end{table*}

\subsection{Ablations, robustness, and qualitative behavior}

The ablations in Table~\ref{tab:ablation} localize the present contribution. Removing \texttt{skip} returns the system to baseline-like performance (28.4\% success and 62.4\% contact), so the improvement comes from informed action/defer decisions rather than an improved grasp or pull primitive. Removing action input also collapses selection behavior, consistent with the offline findings in Table~\ref{tab:prediction}. The V-JEPA~2 representation did not improve the compact model sufficiently under nominal conditions to justify its substantially higher inference latency under the current task and data scale.

\begin{figure}[h!]
    \centering
    \includegraphics[width=\linewidth]{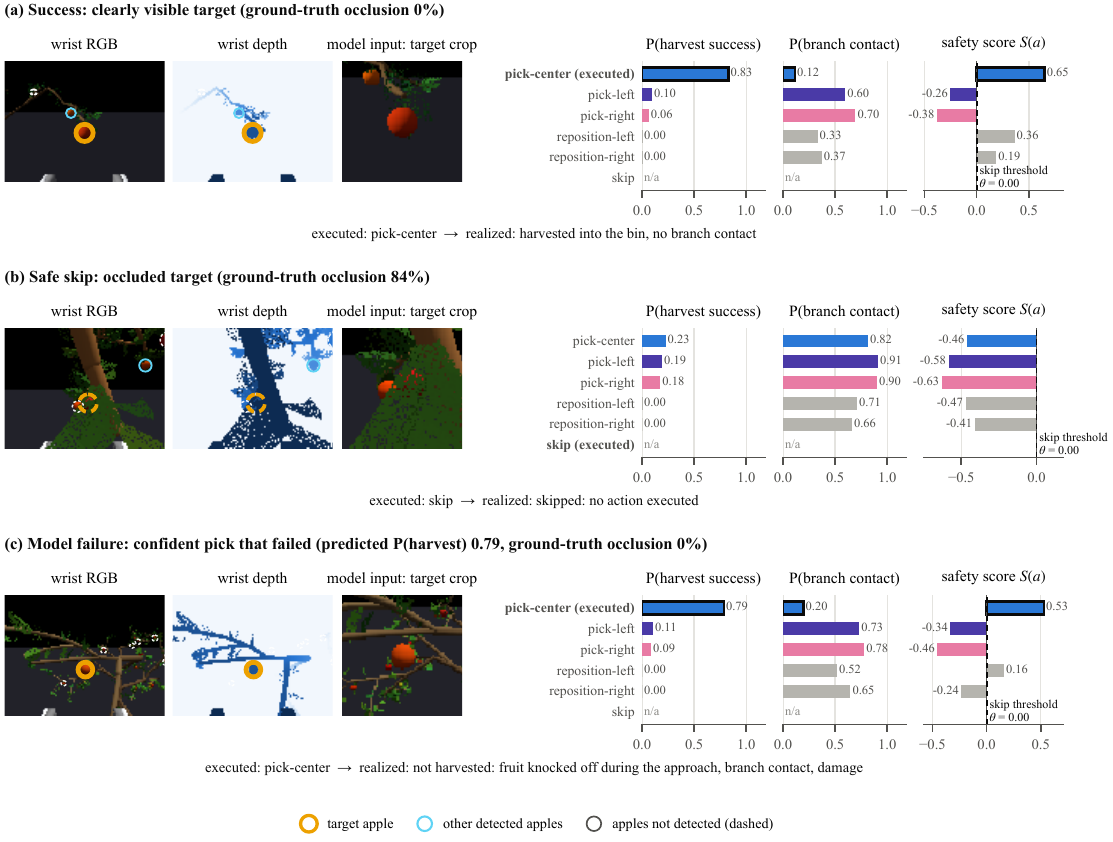}
    \caption{Representative simulated decisions on unseen trees. Each row is one decision of the calibrated planner: wrist RGB and depth (target circled, dashed when the detector missed it; other detected apples in cyan; undetected apples dashed white), the target-centered crop given to the model, and the predicted harvest-success probability, contact probability, and score $S(a)$ of every candidate action with the skip threshold $\theta$; the executed action is outlined. (a) A clearly visible target picked and harvested. (b) A target 84\% occluded by foliage, for which every action scored below $\theta$, so the planner skipped it. (c) A model failure: the planner predicted $P(\text{harvest})=0.79$ for a center pick, but the approaching hand knocked the fruit off, contacted a branch, and caused damage; knock-off is the most frequent failure mode in Table~\ref{tab:failure}. Only the executed action has an observed outcome. All panels are simulator renderings.}
    \label{fig:qualitative}
\end{figure}

Across foliage, fruit-load, illumination, and seed shifts, with eight seeds per cell (Table~\ref{tab:robustness}), the compact model had higher mean success and lower mean contact than both reactive controls in all seven conditions (success 38.3--57.8\% versus 27.7--37.7\%; contact 40.6--49.5\% versus 55.7--69.6\%). Its advantage was smallest for dense fruit (38.3\% versus 33.2\% for detect-and-pick, with overlapping intervals). The V-JEPA~2 variant had lower mean contact than the compact model in all seven conditions and higher mean success in six, with wide intervals, suggesting that pretrained visual features may help under distribution shift at roughly eight times the inference latency. Of the 224 stress-test episodes, 42 (18.8\%) were truncated by non-finite physics; decisions before the stop are included. These stress tests demonstrate qualitative robustness trends, not an estimate of field generalization. Figure~\ref{fig:qualitative} shows a success, a safe skip of an occluded target, and a confident model failure, each with the candidate scores and the realized outcome.

\begin{table*}[t]
\centering\footnotesize
\caption{Eight-seed ablation and alternative-model comparison. Harvest/detachment are per pick; contact/damage are per executed action.}
\label{tab:ablation}
\begin{tabular}{lccccccccc}
\toprule
Controller&Harvest&Detach&Contact&Damage&Skip&Actions/fruit&Throughput&Return&Picks\\
\midrule
Detect-and-pick&30.9&72.9&60.4&31.3&20.7&3.47&.73&$-$0.53&312\\
Reactive retry&29.4&64.0&62.7&28.5&6.6&3.63&.91&$-$0.62&406\\
Full model&45.6&92.9&43.2&20.0&56.0&2.47&.46&.03&139\\
No depth&45.6&87.1&45.0&14.8&73.5&2.15&.35&.14&90\\
No robot state&41.8&85.0&44.0&28.5&62.0&2.63&.42&.00&135\\
No action input&--&--&0.0&0.0&94.4&--&.00&$-$0.01&0\\
No skip&28.4&65.5&62.4&28.3&0.0&3.83&.89&$-$0.54&387\\
TD-MPC2-style&39.1&83.8&49.5&27.8&59.7&3.28&.45&$-$0.04&142\\
TD-MPC2 + V-JEPA~2&44.6&82.4&35.0&22.6&64.8&2.36&.40&.09&115\\
\bottomrule
\end{tabular}
\end{table*}

\begin{table*}[t]
\centering\footnotesize
\caption{Robustness to condition shifts with eight seeds per cell. HS: harvest success per pick (\%); CR: contact rate per executed action (\%); SR: safety-weighted return per robot-minute. The world-model columns use the uncalibrated planner at its validation threshold ($\theta=0.15$), as in Table~\ref{tab:ablation}; WM + V-JEPA~2 is the TD-MPC2-style model with frozen V-JEPA~2 features. Means over seeds; 95\% intervals are in the released summary.}
\label{tab:robustness}
\setlength{\tabcolsep}{3pt}
\begin{tabular}{@{}l*{12}{c}@{}}
\toprule
&\multicolumn{3}{c}{Detect-and-pick}&\multicolumn{3}{c}{Reactive retry}&\multicolumn{3}{c}{World model}&\multicolumn{3}{c}{WM + V-JEPA~2}\\
\cmidrule(lr){2-4}\cmidrule(lr){5-7}\cmidrule(lr){8-10}\cmidrule(l){11-13}
Condition&HS&CR&SR&HS&CR&SR&HS&CR&SR&HS&CR&SR\\
\midrule
Nominal unseen & 35.4 & 55.7 & $-$0.49 & 29.8 & 61.7 & $-$0.86 & 51.4 & 42.5 & 0.22 & 55.9 & 30.8 & 0.24 \\
Low foliage & 36.0 & 55.9 & $-$0.56 & 30.2 & 59.7 & $-$0.86 & 47.9 & 45.2 & 0.13 & 51.4 & 38.1 & 0.15 \\
High foliage & 37.7 & 59.2 & $-$0.49 & 28.2 & 61.2 & $-$0.75 & 57.8 & 41.0 & 0.33 & 49.2 & 22.6 & 0.25 \\
Sparse fruit & 31.9 & 61.8 & $-$0.54 & 30.2 & 61.2 & $-$0.58 & 51.3 & 40.6 & 0.04 & 58.6 & 39.9 & 0.17 \\
Dense fruit & 33.2 & 59.6 & $-$1.04 & 31.4 & 62.7 & $-$1.09 & 38.3 & 43.1 & 0.04 & 48.4 & 37.5 & 0.28 \\
Altered light & 34.0 & 58.5 & $-$0.69 & 29.5 & 64.5 & $-$1.09 & 46.5 & 44.1 & 0.08 & 59.3 & 25.5 & 0.25 \\
Seen seeds & 34.3 & 68.4 & $-$0.65 & 27.7 & 69.6 & $-$1.05 & 47.3 & 49.5 & 0.06 & 50.7 & 48.5 & 0.08 \\
\bottomrule
\end{tabular}
\end{table*}

\subsection{\texorpdfstring{Sensitivity to localization noise}{Sensitivity to localization noise}}
\label{sec:noise}

Table~\ref{tab:noise} reports the noise experiment described in Section~\ref{sec:perception} on the 16 evaluation seeds. Re-running the noise-free condition reproduced Table~\ref{tab:control} (calibrated planner 56.1\% versus 56.4\% success; paired difference $-0.3$ points, $p=0.92$). Offsetting the grasp-servo aim point by $\sigma=5$, 10, and 20~mm changed the calibrated planner's success by $-3.6$, $-1.7$, and $-7.4$ points and detect-and-pick's by $-1.8$, $-1.3$, and $-6.8$ points; none of these paired differences was significant ($p\ge0.085$), although detect-and-pick throughput fell at 20~mm ($-0.20$ fruit per robot-minute, $p=0.031$). Noise on the planner's inputs did not significantly change success at 5--20~mm, but it reduced throughput at 10 and 20~mm ($-0.086$ and $-0.117$ fruit per robot-minute; $p=0.025$ and $0.037$) because the planner abstained more often (skip rate 70.8\% and 67.2\% versus 61.1\% without noise). Detection dropout reduced success by 8.6 points at 10\% ($p=0.006$) but not at 20\% ($+2.0$ points, $p=0.58$); given this non-monotonic pattern and the number of comparisons, we do not interpret the 10\% result as a robust effect. Combining 10~mm input noise, 10\% dropout, and a 10~mm servo offset reduced success by 11.7 points ($p=0.053$) and throughput by 0.137 fruit per robot-minute ($p=0.018$). In every condition, the planner's success (44.4--58.1\%) remained above that of noise-free detect-and-pick (32.8\%). These sensitivities are probably lower bounds: in the simulator the grip closes once the hand is within 2.2~cm of the fruit (4.2~cm after a stall), so centimeter-level aim errors are partly absorbed, whereas a physical gripper may be less forgiving.

\begin{table}[t]
\centering\footnotesize
\caption{Localization-noise sensitivity on 16 evaluation seeds (means). Input noise and dropout affect only the planner's observations; servo offsets affect execution for both controllers. HS: harvest success per pick (\%); CR: contact (\%); FPM: fruit per robot-minute.}
\label{tab:noise}
\setlength{\tabcolsep}{2.5pt}
\begin{tabular}{@{}l*{5}{r}@{}}
\toprule
&\multicolumn{3}{c}{Calibrated planner}&\multicolumn{2}{c}{Detect-and-pick}\\
\cmidrule(lr){2-4}\cmidrule(l){5-6}
Condition & HS & CR & FPM & HS & FPM\\
\midrule
No noise & 56.1 & 38.4 & .56 & 32.8 & .88\\
Servo offset 5 mm & 52.5 & 46.0 & .53 & 31.0 & .84\\
Servo offset 10 mm & 54.4 & 33.6 & .54 & 31.5 & .88\\
Servo offset 20 mm & 48.8 & 46.3 & .51 & 26.1 & .69\\
Input noise 5 mm & 55.6 & 41.9 & .58 & -- & --\\
Input noise 10 mm & 52.5 & 37.0 & .47 & -- & --\\
Input noise 20 mm & 58.1 & 41.0 & .44 & -- & --\\
Dropout 10\% & 47.5 & 43.4 & .50 & -- & --\\
Dropout 20\% & 58.1 & 41.8 & .50 & -- & --\\
Combined & 44.4 & 42.6 & .42 & -- & --\\
\bottomrule
\end{tabular}
\end{table}

\subsection{Checkpoint-restored counterfactual evaluation}
\label{sec:counterfactual}

The initial randomized-action dataset permits estimation of $P(y\mid o,a)$ but records only one action outcome from each state. To evaluate action choice more directly, we implemented per-tree checkpoint and restore within the GPU-batched simulator. A snapshot includes robot and branch state, fruit attachment/tether status, rupture state, collision groups, solver warm-start buffers, and controller state. From the same saved state, we execute skip, center, left, right, both reposition actions, and a repeated center pick. This extension comprises 3,697 complete seven-trial groups from 221 new tree-generation seeds (3,536 domain-randomized trees), totaling 25,879 trials and 12.3~M simulation steps. It remains entirely simulation-only.

\begin{figure}[h!]
    \centering
    \includegraphics[width=\linewidth]{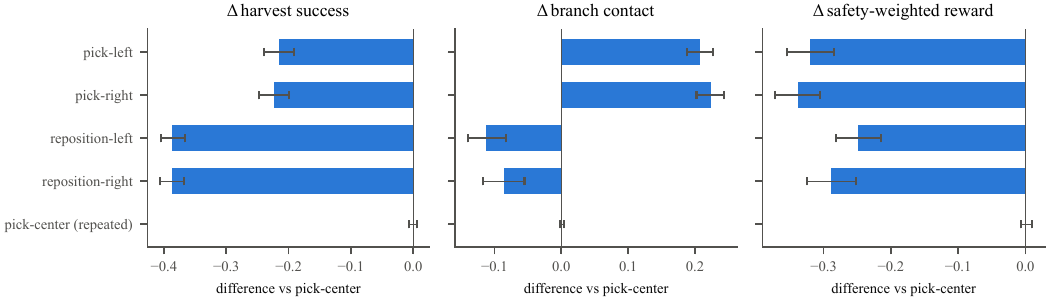}
    \caption{Checkpoint-restored paired action effects from 3,697 simulated decision states. Bars show the mean difference of each action relative to pick-center executed from the same restored state, for harvest success, branch contact, and safety-weighted reward, with 95\% tree-seed bootstrap intervals; the last row (repeated pick-center) shows the size of differences produced by re-running the identical action. Average effects are shown; a lateral pick was nonetheless the oracle-best action in 14.6\% of states (Table~\ref{tab:counterfactual}). All values are simulated.}
    \label{fig:counterfactual}
\end{figure}

Repeated center picks from identical state agreed at 0.96, 0.98, 0.99, and 0.97 for success, detachment, contact, and damage, respectively; Cohen's $\kappa$ was 0.92, 0.92, 0.99, and 0.94. Compared with center picks from the same state, left picks changed success by $-0.216$ [--0.239, --0.191] and contact by $+0.208$ [+0.187, +0.227], while right picks changed success by $-0.224$ [--0.248, --0.200] and contact by $+0.223$ [+0.202, +0.244] (Fig.~\ref{fig:counterfactual}). Nonetheless, a lateral action was the counterfactual oracle's best choice for 540 of 3,697 groups (14.6\%). Thus, center is better on average but not universally optimal; the task requires state-dependent action ranking.

On 371 held-out counterfactual groups, the world model had regret 0.276 relative to the realized oracle, compared with 0.453 for detect-and-pick and 0.356 for the selective detector; its best-action rate was 0.58 versus 0.49 for detect-and-pick. Pooled success AUROC among three pick actions was 0.717 with action input and 0.570 without action input. This pooled statistic is not a pure within-state ranking metric because it also ranks different fruit. We therefore also computed a within-state concordance: for each held-out group, the fraction of pick pairs with different realized outcomes (one harvested, one not) that the model orders correctly, averaged over the 205 groups that contain such a pair. It was 0.735 for the world model (mean of three training seeds; tree-seed bootstrap interval of the first seed 0.700--0.782) and exactly 0.500 for the model without action input, which by construction cannot rank actions within a state. For branch contact (175 informative groups), the corresponding value was 0.729. The model trained with additional counterfactual data reached 0.751 for success and 0.773 for contact.

\begin{table*}[t]
\centering\scriptsize
\caption{Checkpoint-restored evaluation. All values are simulated. Confidence intervals are tree-seed bootstrap intervals where reported.}
\label{tab:counterfactual}
\begin{tabular}{lccc}
\toprule
Analysis & World model / action & Comparator & Result\\
\midrule
Repeat center-pick agreement & success / detachment / contact / damage & identical restored state & .96 / .98 / .99 / .97\\
Paired effect, left vs center & success / contact & same state & $-.216$ / $+.208$\\
Paired effect, right vs center & success / contact & same state & $-.224$ / $+.223$\\
Lateral action is oracle best & any lateral pick & 3,697 groups & 14.6\%\\
Oracle regret & world model / selective detector / detect-and-pick & oracle & .276 / .356 / .453\\
Best-action rate & world model / detect-and-pick & oracle & .58 / .49\\
Pooled pick-success AUROC & action-conditioned / no-action model & three pick actions & .717 / .570\\
Within-state concordance & success / contact & pick pairs in same state & .735 / .729 (no action: .500)\\
\bottomrule
\end{tabular}
\end{table*}

\subsection{Implications, limits, and path to physical validation}
\label{sec:discussion}

The results show a bounded but useful role for an action-conditioned predictive layer. As Tables~\ref{tab:prediction}--\ref{tab:control} show, the model improves simulated target selection and calibrated abstention relative to reactive and detector-only control. The counterfactual results in Table~\ref{tab:counterfactual} add a stronger interpretation: the action set contains genuinely state-dependent choices, not merely a globally preferred center corridor. However, the current action library is deliberately small, and the model does not replace collision-free motion planning. A geometry-aware planner can define feasible trajectories and collision constraints; OrchardWorld-Sim can complement it by forecasting uncertain physical outcomes and choosing among feasible candidate trajectories.

This distinction is important for future crop-load-management robotics. In harvesting, the output should include fruit collection and quality preservation. In green-fruit thinning, the state must include fruitlet size, cluster geometry, and retained-fruit risk; outcomes must include removal success and residual crop load. In pruning, candidate cuts and tool trajectories must be linked to branch motion, cut execution, canopy structure, and long-term horticultural outcomes. The common requirement is a mechanism that estimates whether an intervention is worthwhile before executing it. The present simulation study provides a reproducible decision-modeling scaffold, not proof that any of these operations are solved in field orchards.

The translational plan is sequential. First, a physical proxy platform should measure fruit detachment, branch deflection, contact events, camera error, and grasp failure under controlled conditions. Second, system identification and domain randomization should calibrate geometry, mass, stiffness, friction, sensing artifacts, and actuator error. Third, staged orchard trials should compare simulated and measured action outcomes across matched canopy conditions. Finally, a physical robot should execute controlled safety and harvesting tests, with the simulator and world model refined using measured discrepancies. This sequence preserves the value of large-scale simulation while preventing a simulation score from being misrepresented as field autonomy.

Key limitations are therefore explicit. All reported quantitative findings are simulated. The environment cannot fully represent cultivar-specific peduncle properties, anisotropic plant materials, wind, variable friction, sensing artifacts, hand--eye error, actuator latency, or biological variation. The close-range servo uses live simulated fruit pose (servo-aim offsets of up to 20~mm did not significantly change success, but the simulated grip tolerates centimeter-level errors), vertical approach corridors are not evaluated, and simulator instability truncates a subset of episodes. An action-aware gradient-boosted classifier on the state vector nearly matched the world model offline for success and contact ranking, and a closed-loop comparison with such a planner remains to be done. Reward weights are a design choice; damage was not significantly reduced in all comparisons; and the number of seed-level closed-loop units limits inferential strength. These limitations define the next experiments rather than invalidate the present evidence: the reported result is a reproducible physics-aware target-selection workflow under stated assumptions.

\section{Conclusion and Future Roadmap}
\label{sec:conclusion}

\subsection{Conclusion}
\label{sec:conclusion_summary}

OrchardWorld-Sim extends the OrchardBench simulator with an interventional, seed-disjoint data-generation workflow, a compact action-conditioned latent-dynamics model (15.4\,M parameters), and a calibrated planner that ranks candidate actions and abstains when expected utility is low. Randomized and checkpoint-restored trajectories provide synchronized RGB-D observations, robot state, executed actions, and physical outcomes. The planner was compared with detect-and-pick, reactive-retry, and selective-detector controllers that share the same robot, action interface, low-level pick primitive, decision cap, and evaluation seeds.

On 16 unseen tree-generation seeds, the calibrated planner reached 56.4\% harvest success per attempt and 37.4\% branch contact, compared with 33.1\% and 61.6\% for detect-and-pick and 30.1\% and 63.2\% for reactive retry. These gains came mainly from selective abstention: the planner skipped 64.4\% of decisions, and its throughput (0.56 fruit per robot-minute) was lower than that of detect-and-pick (0.83). Removing the \texttt{skip} action returned performance to baseline levels (28.4\% success and 62.4\% contact), so the improvement stems from deciding when and how to intervene rather than from a better grasp or pull primitive. Against a detector-only selective controller, the world model performed better at three of five matched throughput levels. Offline, an action-aware gradient-boosted classifier on the state vector nearly matched the world model in ranking harvest success and contact (success AP 0.459 versus 0.469), whereas the world model was clearly better at predicting detachment (AUROC 0.778 versus 0.728). The checkpoint-restored analysis showed that a lateral corridor was the best action for 14.6\% of fruit states although center picks were better on average, and the model ranked pick actions within the same state with a concordance of 0.735.

All results are from simulation. The close-range grasp servo uses the simulated fruit position, which makes grasping less sensitive to localization error than on a physical robot; vertical approach corridors were not evaluated; simulator instability stopped 10.3\% of collection batches and truncated 18.8\% of stress-test episodes; and the reward weights in Eq.~\eqref{eq:reward} are a design choice. The simulator also omits cultivar-specific peduncle properties, anisotropic plant materials, wind, variable friction, sensing artifacts, hand--eye error, actuator latency, and biological variation. The results therefore support a reproducible, physics-aware target-selection workflow under stated assumptions, not field autonomy; Section~\ref{sec:roadmap} outlines the physical-proxy validation required before any field-performance claim.

\subsection{Future Roadmap: Physical Proxy Validation}
\label{sec:roadmap}

\begin{figure}[h!]
    \centering
    \includegraphics[width=0.95\linewidth]{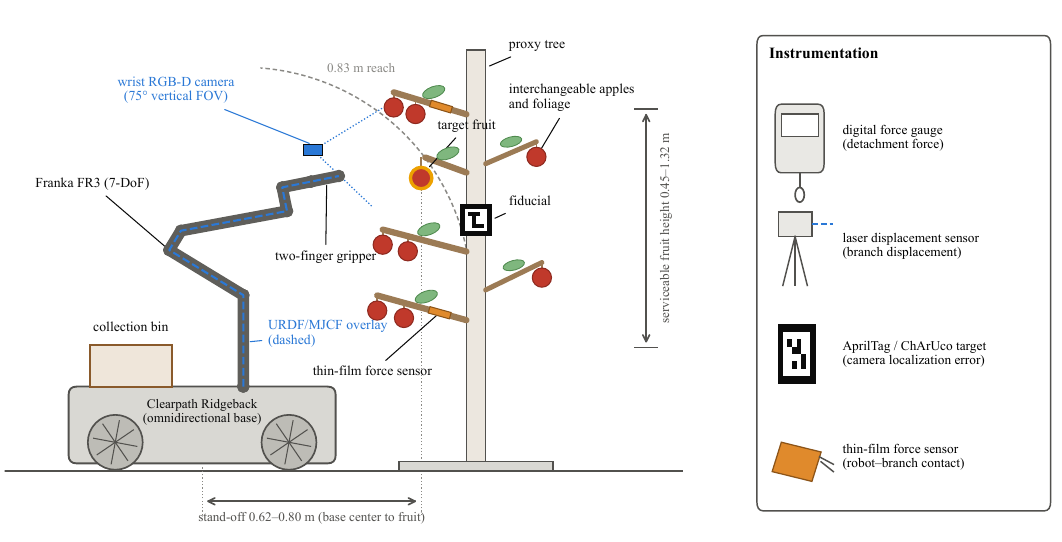}
    \caption{Schematic of the planned physical-proxy validation platform (not a photograph and not measured data). The robot is drawn to scale from the simulator geometry used in this study (Franka FR3 on a Clearpath Ridgeback; same link positions as Fig.~\ref{fig:robot}a); the proxy tree and the instruments are illustrative. Dimensions follow OrchardBench: 0.83~m reach from the shoulder, 0.45--1.32~m serviceable fruit height, and a 0.62--0.80~m stand-off measured from the base center to the fruit. The dashed blue line marks the planned URDF/MJCF overlay used for geometry comparison.}
    \label{fig:proxy_platform}
\end{figure}

\begin{figure}[h!]
    \centering
    \includegraphics[width=\linewidth]{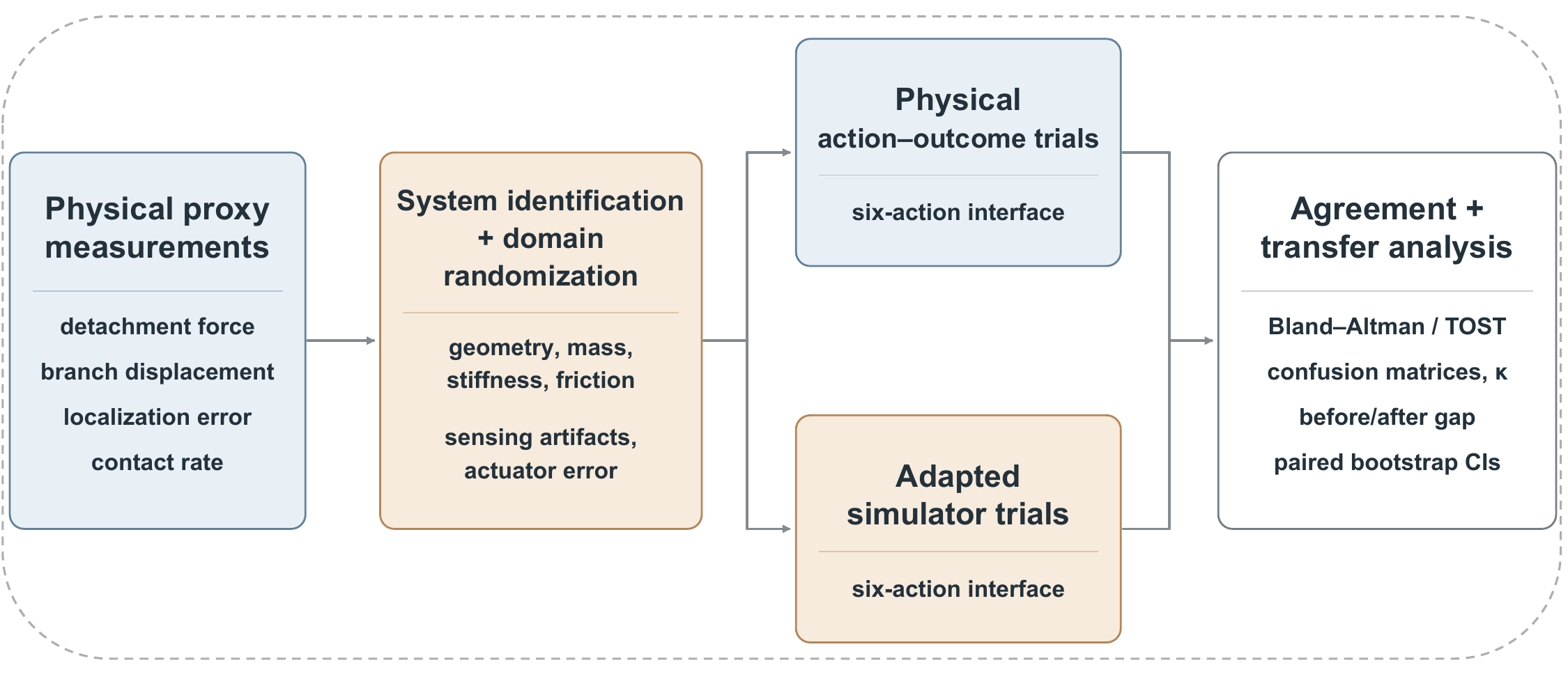}
    \caption{Planned measurement-to-transfer pipeline for the physical-proxy validation. Instrumented measurements feed system identification and domain randomization, which produce an adapted simulator; matched-condition trials then support agreement analysis, paired action-outcome confusion matrices, and the before/after sim-to-real comparison. No stage of this pipeline is reported as a result in the present article.}
    \label{fig:proxy_pipeline}
\end{figure}

The stated sim-to-real pathway establishes the measurements required before any field-performance claim. We organize the next stage as a bounded physical-proxy validation rather than a commercial-orchard trial, because the purpose is to calibrate and test the predictive decision layer, not to demonstrate harvesting throughput in production conditions. Five deliverables define this stage. They are summarized in Table~\ref{tab:proxy_plan} and illustrated in Fig.~\ref{fig:proxy_platform}; the measurement-to-transfer pipeline is shown in Fig.~\ref{fig:proxy_pipeline}.

\begin{table}[t]
    \centering
    \caption{Planned physical-proxy validation deliverables. The table specifies
    the quantities, instruments, simulated counterparts, and planned analyses
    for the follow-up physical-validation study. No measured values are
    reported in the present article.}
    \label{tab:proxy_plan}

    \footnotesize
    \setlength{\tabcolsep}{3pt}
    \renewcommand{\arraystretch}{1.15}

    \begin{tabularx}{\linewidth}{@{}
        l
        >{\raggedright\arraybackslash}X
        >{\raggedright\arraybackslash}X
        >{\raggedright\arraybackslash}X
        >{\raggedright\arraybackslash}X
    @{}}
        \toprule
        Item & Quantity & Instrument & Simulated counterpart & Planned analysis \\
        \midrule

        (i)
        & Platform geometry
        & Calibrated camera, URDF/MJCF
        & OrchardBench robot and proxy tree
        & Overlay and dimension check \\
        \addlinespace

        (ii-a)
        & Detachment force
        & Digital force gauge ($0$--$50\,\mathrm{N}$)
        & Stem tether $14$--$23\,\mathrm{N}$
        & Table; Bland--Altman; TOST \\
        \addlinespace

        (ii-b)
        & Branch displacement
        & Laser/LVDT or three-point bending
        & Beam-based spring--damper
        & Table; Bland--Altman; TOST \\
        \addlinespace

        (ii-c)
        & Localization error
        & AprilTag/ChArUco, 15--20 poses
        & Ray-cast depth; $5/10/20\,\mathrm{mm}$ noise
        & Table; Bland--Altman; TOST \\
        \addlinespace

        (ii-d)
        & Contact rate
        & Joint torque or thin-film sensor
        & Contact label ($<2\,\mathrm{mm}$, $\ge 5\,\mathrm{cm}$)
        & Table; Bland--Altman; TOST \\
        \addlinespace

        (iv)
        & Action--outcome labels
        & Six-action interface
        & Checkpoint-restored trials
        & Confusion matrices; $\kappa$; agreement rates \\
        \addlinespace

        (v)
        & Success and contact
        & Full physical-proxy trials
        & Adapted vs.\ unadapted planner
        & Four-condition gap; paired bootstrap CIs \\

        \bottomrule
    \end{tabularx}
\end{table}

The deliverables are (i) a photograph and CAD/URDF overlay of the physical robot and proxy tree, aligned to a calibrated camera pose; (ii) a calibration table comparing measured and simulated detachment force (digital force gauge, on the order of 30 samples per cultivar and ripeness condition, against the 14--23~N range), branch displacement (static loading or three-point bending), camera localization error (AprilTag or ChArUco targets over 15--20 wrist-camera poses, compared with the noise-free and 5/10/20~mm conditions of Section~\ref{sec:noise}), and contact rate (joint-torque or thin-film sensing mapped onto the simulator's contact definition); (iii) Bland--Altman plots or equivalence tests (TOST) with bounds fixed before data collection, for example $\pm2$~N, $\pm5$~mm, $\pm10$~mm, and $\pm10$ percentage points; (iv) paired physical-versus-simulated action-outcome confusion matrices for detachment, harvest success, contact, and damage, reported with Cohen's $\kappa$ for comparison with the 0.92--0.99 repeatability observed in simulation; and (v) a sim-to-real transfer analysis of success and contact across simulated and physical, unadapted and adapted conditions, with paired bootstrap confidence intervals.

None of these results are available in the current article, and the present manuscript should not be read as claiming them. The value of the roadmap is that it preserves the scalability of the simulation study while preventing a simulation score from being misrepresented as field autonomy. Beyond harvesting, the same decision-modeling scaffold extends naturally to green-fruit thinning and pruning, where the state must include fruitlet size, cluster geometry, retained-fruit risk, branch motion, cut execution, and long-term horticultural outcomes. The common requirement across these operations is a mechanism that estimates whether an intervention is worthwhile before executing it; OrchardWorld-Sim provides a reproducible foundation for that mechanism and a staged pathway to physical validation.

\section{Appendix : State Vector}
\label{app:state}

Table~\ref{tab:state} lists the 54 state variables in the order used by the released code. Every variable is z-scored with the training-split mean and standard deviation (standard deviation floored at $10^{-3}$). When the detector does not see the target in the current frame, the detection flag, radius, pixel count, and residual are set to zero, and the position variables come from the persistent track. No ground-truth fruit pose, stem strength, or occlusion value enters the model.

\begin{table}[h]
\centering\footnotesize
\caption{The 54-dimensional state vector $x_t$. B: robot base frame; C: wrist-camera frame; W: world frame.}
\label{tab:state}
\setlength{\tabcolsep}{2.5pt}
\begin{tabular}{@{}l>{\raggedright\arraybackslash}p{6.6cm}ll@{3.5 cm}}
\toprule
Index & Variable & Unit & Source\\
\midrule
1--9 & FR3 arm (7) and finger (2) joint positions & rad / m & robot state\\
10--18 & the same joints' velocities & rad/s, m/s & robot state\\
19--21 & base velocity $(v_x,v_y,\omega_z)$, W & m/s, rad/s & robot state\\
22--25 & wrist orientation (unit quaternion), B & -- & kinematics\\
26--28 & wrist (tool-center-point) position, B & m & kinematics\\
29--31 & tracked target position, B & m & detector track\\
32--34 & tracked target position, C & m & detector track\\
35 & live detection in current frame & 0/1 & detector\\
36 & fitted sphere radius & m & detector\\
37 & $\log(1+\text{pixel count})$ & -- & detector\\
38 & sphere-fit RMS residual & cm & detector\\
39--40 & target image coordinates $(u/W,\,v/H)$ & -- & track projection\\
41 & horizontal base--target distance & m & detector track\\
42 & target height, W & m & detector track\\
43 & detections in current frame & count & detector\\
44 & decisions already made on this fruit & count & episode history\\
45 & picks already made on this fruit & count & episode history\\
46--52 & previous action, one-hot (six actions + none) & 0/1 & episode history\\
53 & previous action caused branch contact & 0/1 & episode history\\
54 & previous action detached the target & 0/1 & episode history\\
\bottomrule
\end{tabular}
\end{table}

\section*{Acknowledgment}
This project was initiated in response to a proposal submitted to the Huang
Complex Supercomputing Seed Fund at Oregon State University. That application
was a major motivation for building the workflow reported here and for
planning the computing resources needed for a future real-orchard data
platform. No funding from that program has been received to date, and no
results in this article depend on it. The authors also acknowledge the University of the Peloponnese for
institutional support and access to resources used in this study. The authors
thank Cindy Grimm of Oregon State University for reading the manuscript and
for her constructive feedback.  Additionally, the authors thank the maintainers of OrchardBench, NVIDIA Newton, MuJoCo-Warp, and Warp
for the open software on which this workflow is built. We gratefully acknowledge Humphrey Munn for developing and openly sharing OrchardBench, introduced in \textit{OrchardBench: A Physically-Grounded, GPU-Parallel Apple-Orchard Simulation Benchmark for Agricultural Robotics} \cite{Munn2026OrchardBench}, which provided the simulation foundation for this work.

\section*{Statement on AI Writing Assistance}
AI assistants (Claude, Anthropic and Grammarly) were utilized to enhance grammatical accuracy and refine sentence structure; all AI-generated revisions were thoroughly reviewed and edited for relevance.

\section*{Data and Code Availability}
Code, configuration files, pinned software versions, run logs, and generated
results are publicly available at
\url{https://github.com/SustainableFieldRoboticsLab/OrchardWorld}.
The simulated rollouts, training arrays, and trained model checkpoints are archived on Zenodo at
\url{https://doi.org/10.5281/zenodo.23572538}.

\section*{Declaration of Competing Interest}
The authors declare that they have no known competing financial interests or personal relationships that could have appeared to influence the work reported in this paper.

\bibliographystyle{unsrt}  
\bibliography{references}






\end{document}